\documentclass[11pt]{article}

\usepackage[margin=1in]{geometry}
\usepackage[T1]{fontenc}
\usepackage{lmodern}
\usepackage{microtype}
\usepackage{graphicx}
\usepackage{xcolor}
\usepackage{subcaption}
\usepackage{booktabs}
\usepackage[round,authoryear]{natbib}
\usepackage[colorlinks=true,linkcolor=blue!60!black,citecolor=blue!60!black,urlcolor=blue!60!black]{hyperref}
\usepackage{amsmath}
\usepackage{amssymb}
\usepackage{mathtools}
\usepackage{amsthm}
\usepackage[capitalize,noabbrev]{cleveref}
\newcommand{\relu}{\operatorname{ReLU}}

\newcommand{\KL}{\operatorname{KL}}
\newcommand{\figw}{\columnwidth}   
\newcommand{\condA}{\textsc{Dense}}
\newcommand{\condB}{\textsc{PerHead}}
\newcommand{\condC}{\textsc{Summed}}
\newcommand{\condCm}{\textsc{Summed-M}}
\newcommand{\condD}{\textsc{Indexer}}
\newcommand{\fitcol}[1]{\resizebox{\ifdim\width>\columnwidth\columnwidth\else\width\fi}{!}{#1}}
\renewcommand{\figw}{0.62\linewidth}

\title{Does Sparse Attention Fail the Heads That Copy?}
\author{%
  Rivujit Das\thanks{Equal contribution.}\\
  New York University\\
  \texttt{rd3681@nyu.edu}
  \and
  Srirupa Datta\footnotemark[1]\\
  New York University\\
  \texttt{sd6217@nyu.edu}
}

\date{}

\begin{document}
\maketitle

\begin{abstract}
Sparse attention makes long inputs cheaper by letting each token read only a small number of earlier tokens.
DeepSeek Sparse Attention (DSA), used in recent large open models, chooses these tokens with a small network, the indexer, trained to mimic the model's full attention.
All attention heads in a layer then read the same chosen tokens.
However, a few heads do specialised jobs, such as induction heads, which copy a pattern seen earlier in the text.
Tokens chosen to suit all heads together can miss the ones these heads need, and perplexity, the usual check, cannot detect this.
We propose a test that compares the indexer's choices with the best possible choices, and measures how much accuracy is lost to the small budget, to sharing one set across heads, and to imperfect mimicry.
On DSA indexers trained on Qwen3 models following DeepSeek's first training stage, sharing and imperfect mimicry each cost a copying task 20--30 points when many planted look-alike sequences compete for the budget, while perplexity barely changes.
The loss comes from a small group of copying heads whose needed tokens the indexer misses.
Letting only these heads add a few dozen of their own tokens to the shared set improves accuracy by 13 points over spending the same extra reads on a larger shared set.
\end{abstract}

\section{Introduction}
\label{sec:intro}

Attention lets every new token read all earlier tokens, so its cost grows quickly with the length of the input.
Sparse attention reduces this cost by letting each token read only a small number of earlier tokens.
DeepSeek Sparse Attention (DSA)~\citep{deepseekv32} chooses these tokens with a small network, the \emph{indexer}, placed before each attention layer.
The indexer scores every earlier token, keeps the highest-scoring ones, and all attention heads in the layer then read only those.
It is trained to mimic the layer's full attention, added up over all heads.
DSA is used in DeepSeek-V3.2 and GLM-5~\citep{deepseekv32,glm5}, and DeepSeek-V4 uses a variant of it~\citep{deepseekv4}.

Attention heads, however, do not all do the same job.
A few heads carry out specific tasks that the model relies on.
An \emph{induction head}, for example, finds where the current token appeared earlier and reads the token that came next, so the model can continue a repeated pattern~\citep{olsson2022induction}. \emph{Retrieval heads} copy a specific earlier fact into the output~\citep{wu2025retrieval}.
DSA gives every head in a layer the same set of tokens, chosen to suit the heads as a group.
If the tokens a copying head needs matter little to the other heads, the shared set can leave them out, and the model can fail to copy.
Perplexity, the usual check, cannot detect this. Learned token selectors are usually judged by perplexity, which averages over every token and is dominated by the many tokens that need no copying.
Earlier studies compare the trained selector with the best possible shared set~\citep{wang2026oracleprefill,lostinafewheads}, but that set is still shared across all heads or within a key--value group, so they cannot show what sharing costs.

We propose a test that measures these costs separately.
On the same input, we compare three ways of choosing tokens. In the first, each head chooses its own best tokens. In the second, one shared set is chosen from the heads' combined attention, which is what the indexer is trained to mimic. In the third, the trained indexer chooses.
The gaps between them show how much accuracy is lost to the small budget, to sharing one set, and to the indexer's imperfect mimicry.
To find which heads cause the loss, we then give a chosen group of heads their own tokens while all other heads keep the indexer's set.
We train DSA indexers on frozen Qwen3 models following DeepSeek's first training stage~\citep{deepseekv32}, as other indexer studies do~\citep{wang2026oracleprefill,dai2026positionskipped}, and test them on a copying task into which we plant look-alike sequences.

Sharing and imperfect mimicry each cost this task a large part of its accuracy, while perplexity barely changes, and most of the indexer's extra loss comes from a small group of copying heads whose needed tokens it misses.
Giving these heads a full set of their own tokens recovers much of the loss but costs many extra reads.
We therefore propose a targeted fix, in which each copying head keeps the shared set and adds only a few dozen of its own most-attended tokens.
This fix recovers most of the indexer's extra loss and clearly beats spending the same extra reads on a larger shared set.

Our contributions are summarized as follows.
\begin{itemize}
  \item We show that a shared, learned token selector can fail the few heads that copy, and that perplexity does not reveal this failure (\cref{sec:results}).
  \item We propose a test that separates the accuracy lost to the small budget, to sharing one set across heads, and to imperfect mimicry, and traces the loss to individual heads (\cref{sec:method,sec:heads}).
  \item We propose a targeted fix that lets the copying heads add a few of their own tokens to the shared set, and show that it beats a larger shared set of the same cost (\cref{sec:fix}).
\end{itemize}

\section{Preliminaries}
\label{sec:prelim}

We study whether one set of tokens, shared by all heads in a layer and chosen by a learned indexer, keeps the tokens that a few copying heads need.
This section describes how heads attend, how DSA chooses the shared set, and how its indexer is trained.

\paragraph{Attention heads and sparse attention.}
In each layer, head $h$ assigns the query token at position $t$ a probability $a_h[t,s]$ over every earlier position $s\le t$ and reads a weighted average of their values.
Sparse attention restricts this average to a set $S_t$ of at most $k$ positions; the probabilities are renormalised over $S_t$.
If each head may choose its own set, every head can keep the tokens it attends to most.
DSA instead uses one set $S_t$ for all heads of a layer.

\paragraph{The DSA indexer.}
For each layer, the indexer gives every earlier token $s$ a score
\begin{equation}
  I[t,s] = \sum_{j=1}^{H_I} w[t,j]\,\relu\!\big(q_I[t,j]\cdot k_I[s]\big),
  \label{eq:indexer}
\end{equation}
where the small query vectors $q_I[t,j]$ and weights $w[t,j]$ are computed from token $t$, and one small key $k_I[s]$ is computed from token $s$.
The set $S_t$ is the $k$ highest-scoring positions.
The indexer is much cheaper than attention because it has few heads ($H_I$) and small vectors.

\paragraph{How the indexer is trained.}
DeepSeek first trains the indexer with the model frozen, so that its scores mimic the model's attention added up over all $H$ heads:
\begin{equation}
  \begin{aligned}
  p[t,s] &= \frac{\sum_h a_h[t,s]}{\sum_{s'}\sum_h a_h[t,s']},\\
  \mathcal{L} &= \KL\!\big(p[t,\cdot]\,\|\,\mathrm{softmax}(I[t,\cdot])\big),
  \end{aligned}
  \label{eq:target}
\end{equation}
and then continues training the model and indexer together with sparse attention switched on~\citep{deepseekv32}.
The target $p$ is where the concern about copying heads arises, because a token that only one head attends to contributes only that head's share of the total.

\section{Locating the lost accuracy}
\label{sec:method}

Our test asks whether the shared set chosen by a trained indexer leaves copying heads without the tokens they need.
Answering this requires knowing not only how much accuracy is lost, but also why.
A loss of accuracy under the trained indexer can have three causes.
The budget of $k$ tokens may be too small, sharing one set across heads may leave some heads without what they need, or the indexer may mimic its training target imperfectly.
We separate these causes by running four selections on the same input, each of which adds one cause to the one before.

\begin{figure}[t]
\centering
\includegraphics[width=\figw]{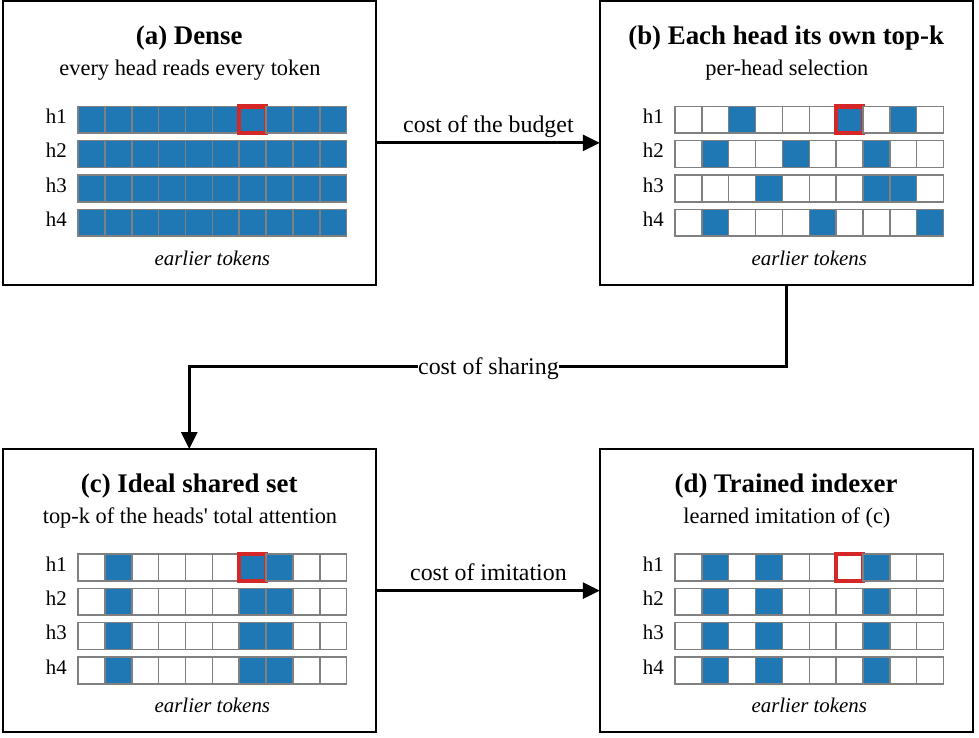}
\caption{The four selections, drawn for four heads, ten earlier tokens and a budget of $k{=}3$ (illustrative). Filled cells are the tokens each head reads. (a) Full attention reads every token. (b) Each head keeps its own $k$ most-attended tokens. The loss from (a) is the cost of the budget. (c) All heads share the $k$ tokens with the most total attention, the set the indexer is trained to mimic. The loss from (b) is the cost of sharing. (d) All heads share the trained indexer's set. The loss from (c) is the cost of imperfect mimicry. The red outline marks the one token that head~1, a copying head, needs. The best shared set keeps it and the indexer misses it.}
\label{fig:method}
\end{figure}

\paragraph{Four selections.}
\condA{} uses full attention and serves as the reference.
\condB{} lets each head keep its own $k$ most-attended tokens, so it adds only the small budget.
\condC{} gives all heads one shared set, the $k$ tokens with the most attention added up over heads ($p$ in \cref{eq:target}). This is exactly the set the indexer is trained to mimic, so it adds sharing.
\condD{} gives all heads the set chosen by the trained indexer, so it adds imperfect mimicry.
The drop between each selection and the next is therefore the cost of one cause (\cref{fig:method}).
In every selection, each token reads $k$ earlier tokens plus itself, all layers are sparse at once, and each layer chooses from the outputs of the sparse layers below it, as in a deployed model.
We also test two other ways of building a shared set. \textsc{Max} ranks each token by the highest attention any single head gives it, and \textsc{Quota} splits the budget equally among heads.

\paragraph{Tracking each head.}
Accuracy shows how much is lost but not which heads lose their tokens.
Before any sparse run, we label each head on separate data (\cref{app:heads}) as an induction head, a retrieval head, a previous-token head, which mostly reads the token just before the current one, or a \emph{majority} head, meaning any other head.
Then, at each position where the model produces part of the answer, we check two things for every head.
The first is whether the selection keeps the token this head would attend to most if it could read every token, ignoring the first token of the input, which receives a large share of attention in most heads regardless of its content~\citep{gu2024sink}.
The second is whether the selection keeps the token the task needs.
We report how often each check succeeds, averaged over all heads of a type and all answer positions.

\paragraph{Tasks.}
To check whether the right tokens are kept, we need tasks in which we know which earlier tokens the model must read.
In the \emph{induction} task, a random sequence of 32 tokens is placed in ordinary book text and repeated at the end, and we measure how often the model predicts each token of the repeat correctly.
Each prediction requires finding the current token in the first copy and reading the token after it, which is the job of induction heads, so the task needs many earlier positions at once.
To make other content compete for the budget, we add \emph{distractors}, which are further random 32-token sequences placed throughout the text.
They have the same form as the target but share none of its tokens, so they draw attention without helping. Distractors in the same format as the target have been reported to hurt long-context retrieval most~\citep{ghaffari2026poisoning}.
At 8K context, 16 distractors fill 6\% of the input and 128 fill half of it.
We also use two tasks~\citep{hsieh2024ruler} adapted from RULER.
The \emph{needle} task asks for one number hidden in the text, so it needs a single earlier position.
\emph{Variable tracking} follows a chain of assignments such as \texttt{X=5, Y=X} to name every variable holding a given value, so it needs several.
\Cref{app:tasks} gives the details of every task.

\section{Experiments}
\label{sec:experiments}

\subsection{Setup}
\label{sec:setup}
We use Qwen3-1.7B-Base~\citep{qwen3}, which has 28 layers of 16 heads.
Its 448 heads include 15 induction, 19 retrieval and 6 previous-token heads, and some heads belong to more than one type.
We train three indexers with different random seeds, following DeepSeek's first training stage with the model frozen (\cref{app:indexer}).
They match their target closely. On held-out text, their perplexity is within 0.01 of perplexity under \condC{} (3.86 against 3.85).
The budget of $k{=}256$ tokens is 3.1\% of an 8K context, the same fraction that DeepSeek-V3.2's 2,048 tokens are of a 64K context, so our setting is no sparser than deployment.
Each test uses 100 new prompts.
We report 95\% bootstrap confidence intervals over prompts, paired across selections. Where one test covers two comparisons, such as sharing and mimicry, we report 97.5\% intervals instead, so that the two comparisons together keep a 95\% level.

\subsection{Sharing and mimicry both cost accuracy}
\label{sec:results}
We first ask whether the indexer's training target is itself the problem.
It is not. Under \condC{}, copying heads keep the token they attend to most even more reliably than other heads, because they concentrate their attention so sharply on it.
Building the shared set in other ways does not help either, since \textsc{Max} and \textsc{Quota} score within two points of \condC{} on induction with 128 distractors.

The target serves copying heads, but a small shared budget can still run out.
\Cref{tab:phase2} shows that it does once distractors are present.

\begin{table}[t]
\caption{Accuracy of Qwen3-1.7B-Base at 8K context under each selection. $D$ is the number of distractors and $k$ the budget per query. \condD{} is the mean of three trained indexers (range in parentheses). The last column gives the cost of imperfect mimicry with its 95\% CI. The text reports the 97.5\% interval for the same comparison, which is slightly wider (\cref{sec:setup}). 100 new prompts per row.}
\label{tab:phase2}
\centering\small\setlength{\tabcolsep}{2.5pt}
\fitcol{%
\begin{tabular}{@{}llrrrrl@{}}
\toprule
Task, $D$ & $k$ & \condA & \condB & \condC & \condD{} (range) & \condC$-$\condD \\
\midrule
Induction, 0   & 256 & .967 & .958 & .945 & .915 (.90--.93) & $+.030$ [.023, .039] \\
Induction, 16  & 256 & .966 & .958 & .942 & .883 (.86--.92) & $+.058$ [.046, .071] \\
Induction, 128 & 128 & .926 & .771 & .405 & .189 (.15--.22) & $+.215$ [.187, .245] \\
Induction, 128 & 256 & .926 & .880 & .584 & .371 (.32--.45) & $+.212$ [.184, .242] \\
Induction, 128 & 512 & .926 & .912 & .850 & .702 (.61--.83) & $+.148$ [.125, .173] \\
Var.\ track., 0 & 256 & .846 & .838 & .752 & .514 (.49--.55) & $+.238$ [.201, .275] \\
Needle, 0      & 256 & .990 & 1.00 & 1.00 & 1.00 & \phantom{$+$}.000 \\
\bottomrule
\end{tabular}}
\end{table}

\begin{figure}[t]
  \centering
  \includegraphics[width=\figw]{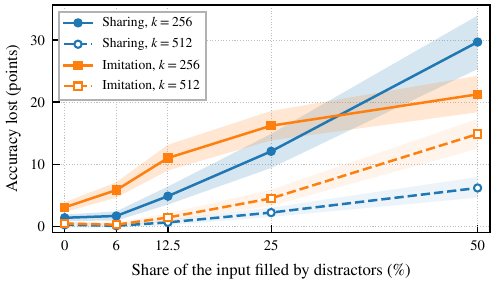}
  \caption{Accuracy lost to sharing (\condB{} against \condC{}) and to imperfect mimicry (\condC{} against \condD{}) on the induction task at 8K, as distractors fill more of the input. Solid lines use $k{=}256$ and dashed lines $k{=}512$. Bands are 95\% confidence intervals over 100 prompts. Qwen3-1.7B, mean of three indexer seeds.}
  \label{fig:share}
\end{figure}

With 128 distractors and $k{=}256$, letting each head choose its own tokens stays within 5 points of full attention, but one shared set loses 30 points ($+0.297$, 97.5\% CI [0.248, 0.346]).
The trained indexer loses a further 21 points ($+0.212$ [0.179, 0.246]), so together sharing and mimicry halve accuracy.
Both losses are small when few distractors are present, grow steadily as distractors fill more of the input (\cref{fig:share}), and shrink as the budget grows.
Variable tracking, which also needs several earlier positions, loses 24 points to mimicry even without distractors, whereas the needle task, which needs only one, loses nothing.
Yet perplexity under the indexer stays within 0.01 of its target.

The same pattern holds at a longer context and in a smaller model.
At 16K, with indexers continued on 16K windows (\cref{app:indexer}) and the same 128 distractors, sharing costs 39 points ($+0.387$ [0.341, 0.432]) and mimicry a further 11 ($+0.109$ [0.072, 0.148]).
In Qwen3-0.6B-Base at 8K, both costs are smaller but remain clear, at 11 points for sharing ($+0.107$ [0.084, 0.133]) and 7 for mimicry ($+0.071$ [0.047, 0.097]).

\subsection{Sharing costs coverage per head, not memory traffic}
\label{sec:budget}
\begin{figure}[t]
\centering
\includegraphics[width=\figw]{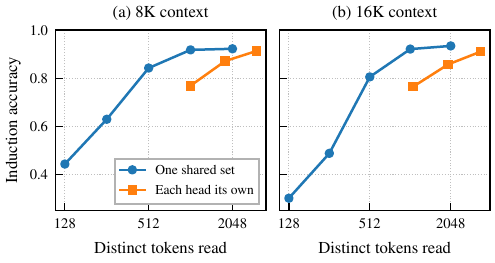}
\caption{Induction accuracy with 128 distractors against the number of distinct tokens a layer reads per query. One shared set (budgets 128 to 2,048) against per-head selection (budgets 128, 256 and 512, whose union over a layer's heads is about seven times larger). At equal reads, the shared set is as accurate or better. 100 prompts per point, separate from the main evaluation.}
\label{fig:budget}
\end{figure}

Per-head selection reads more distinct tokens in total, so its advantage could come from extra memory traffic rather than from avoiding sharing.
At $k{=}256$, the heads of a layer together read about seven times $k$ distinct tokens under \condB{}.
\Cref{fig:budget} compares the two at equal traffic.
A shared set of 1,024 tokens already beats per-head selection at $k{=}256$, and a shared set as large as the per-head union (\condCm) recovers full accuracy.
At equal memory traffic, sharing therefore costs nothing, which supports DSA's choice of one shared set for memory-bound decoding.
The cost of sharing comes from the smaller budget that each head effectively receives.

\subsection{The trained indexer misses the copying heads' tokens}
\label{sec:heads}
\begin{figure}[t]
\centering
\includegraphics[width=\figw]{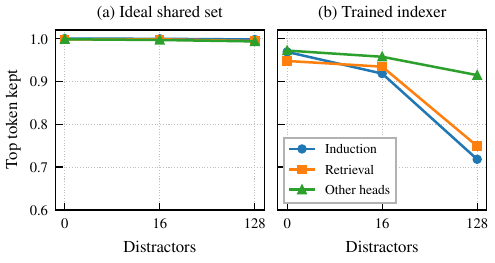}
\caption{How often a head's most-attended token (ignoring the first token) is kept at the answer positions of the induction task, by head type, as distractors increase. 8K context, $k{=}256$, 100 new prompts. The trained indexer is the mean of three seeds. In the left panel the three lines overlap. This analysis is exploratory.}
\label{fig:heads}
\end{figure}

The best shared set serves copying heads, so the indexer's extra loss must come from how it mimics that set.
\Cref{fig:heads} shows where its mistakes fall.

Without distractors, the indexer keeps each head type's most-attended token about equally often.
With 128 distractors, \condC{} still keeps over 99\% of them, but the indexer keeps only 71--77\% for induction and retrieval heads, against 91--92\% for majority heads.
It also keeps the token the task needs at only 42--50\% of answer positions, against 79\% under \condC{}.
The indexer's mistakes therefore fall mostly on the heads that copy.

\subsection{Giving copying heads their own tokens recovers the loss}
\label{sec:restore}
Missing these tokens could be a side effect of the lost accuracy rather than its cause.
To test the cause, we let one group of heads choose their own $k$ tokens while all other heads keep the indexer's set, and compare each group with as many randomly drawn heads from the same layers.

\begin{table}[t]
\caption{Induction accuracy with 128 distractors (8K, $k{=}256$) when a group of heads chooses its own $k$ tokens and all other heads use the trained indexer's shared set. Mean of three indexers; random heads averaged over three draws. 100 new prompts, separate from those of \cref{tab:phase2}.}
\label{tab:restore}
\centering\small\setlength{\tabcolsep}{4pt}
\begin{tabular}{@{}lr@{}}
\toprule
Selection & Accuracy \\
\midrule
\condD{} & .387 \\
\condD{}, 15 random heads choose their own & .377 \\
\condD{}, 15 induction heads choose their own & .485 \\
\condD{}, 19 retrieval heads choose their own & .501 \\
\condD{}, all 24 induction and retrieval heads & .514 \\
\midrule
\condC{} (best shared set) & .604 \\
\condB{} (every head chooses its own) & .879 \\
\bottomrule
\end{tabular}
\end{table}

Fifteen induction heads recover 11 points more than fifteen random heads ($+0.108$, 97.5\% CI [0.083, 0.134]), and retrieval heads recover as much (\cref{tab:restore}).
Restoring all 24 induction and retrieval heads, 5\% of the model's heads, recovers 59\% of the gap between the indexer and \condC{}, while random heads recover nothing.
The indexer's extra loss is therefore largely a failure to keep the few tokens that these heads need.

\subsection{A targeted fix}
\label{sec:fix}
Full restoration is costly, since each restored head reads up to $k$ further tokens, which for 24 heads means up to 86\% more reads.
We therefore tested a targeted version in which each of the 24 heads keeps the shared set and adds only its own 32 most-attended tokens.
This adds at most 11\% more reads, so we compare it with a shared budget raised by the same number of reads ($k{=}284$, \cref{app:budget}).
To choose its added tokens, each of these heads scores every earlier token, as the indexer already does for every layer, so this scoring covers 24 of the model's 448 heads.
With 128 distractors, the targeted fix scores .562 against .434 ($+0.128$, 95\% CI [0.105, 0.151]), and every indexer seed improves.
The same change applied to random heads gives no gain (.393 against .389).
In an exploratory variant, adding 16 tokens instead of 32 works even better (.581 against .407) and recovers 84\% of the gap to \condC{}.
Copying heads therefore need only a handful of their own tokens, and giving them these is a far better use of extra reads than enlarging the shared set.

\section{Related work}
\label{sec:related}

DSA~\citep{deepseekv32}, GLM-5~\citep{glm5} and DeepSeek-V4~\citep{deepseekv4} choose tokens with a learned indexer and share one set across all heads of a layer. Block-sparse methods also share selections among heads, within each key--value group in NSA~\citep{yuan2025nsa} and MiniMax Sparse Attention~\citep{lai2026msa}, and across all heads of a layer in MiniMax Sparse Attention~2~\citep{lai2026msa2}.
Follow-up work makes the indexer cheaper, by reusing selections~\citep{bai2026indexcache,zan2026longcat} or sharing an indexer cache~\citep{latentindex} across layers, routing each query to fewer indexer heads~\citep{zhou2026misa}, or sharing one scan across neighbouring queries~\citep{liu2026pivot}, and distils indexers from a frozen model, as we do~\citep{wang2026oracleprefill,dai2026positionskipped}.
Such selectors are often checked with perplexity, which can stay flat while accuracy on a multi-key retrieval task drops~\citep{lai2026msa2}.
\citet{ding2026lowerbound} prove limits that hold for every selector of this kind, whereas the failure we study comes from how a selector is trained.
None of this work asks whether a set shared across heads fails the few heads that copy, which is the question we study.

A common way to diagnose a learned selector is to compare it with the best possible selection under the same budget.
\citet{wang2026oracleprefill} use the head-averaged top-$k$ of full attention, our \condC{}, as a reference for separating what the budget allows from the indexer's errors, and \citet{lostinafewheads} use exact attention mass to show that block selectors rank the needed block too low.
Other studies measure how well an indexer's choices match each head's own top tokens~\citep{xiu2025nativetopk} or how much of each head's attention mass they keep~\citep{latentindex}, averaged over heads.
Because the reference is itself shared, or the measure is averaged over heads, these comparisons cannot show what sharing costs.
We add per-head selection as a second reference and track what each head keeps.

Whether heads need their own tokens has been studied mainly at equal budget.
\citet{song2026jssa} find that one set per layer, formed by voting over heads, costs up to 5.3 RULER points against per-head selection at 128K, while exact per-head selection tolerates high sparsity in larger models~\citep{joshi2026illusion}, and in long reasoning the important tokens are largely shared across heads~\citep{yang2025lessismore}.
These studies compare sharing with per-head selection, but they do not separate the cost of sharing from the cost of training a selector to mimic its target.
We separate the two, and show that at equal memory traffic sharing itself costs nothing.

A few heads are known to matter most for retrieval.
In key--value cache compression, keeping the full cache for retrieval heads preserves long-context retrieval~\citep{tang2024razor,xiao2024duo,zhou2026rtpurbo}, per-head budgets help~\citep{feng2024adakv,fu2024headkv}, and when tokens are chosen jointly across heads, other heads can dominate the choice and evict the tokens that retrieval heads need~\citep{lin2025compresskv}.
For sparse attention, \citet{lostinafewheads} show that block selectors fail a few ``blind'' heads on a multi-key retrieval task, and that giving those heads full attention recovers most of the loss. Our restoration test follows the same logic.
They also find that the fully trained indexer of DeepSeek-V3.2 loses nothing on this task, and note that a set shared by all heads cannot leave a head blind in their sense.
We show that a shared token-level indexer can still miss the tokens that copying heads need, through imperfect mimicry rather than block pooling, and that letting these heads add a few of their own tokens repairs most of the indexer's extra loss.

\section{Conclusion and limitations}
\label{sec:limitations}
We asked whether one set of tokens shared by all heads in a layer, as in DSA, fails the few heads that copy.
The best possible shared set keeps the tokens these heads attend to most, but it loses accuracy when many planted look-alike sequences compete for a small budget, and the trained indexer loses considerably more.
Most of this extra loss comes from a small group of induction and retrieval heads whose needed tokens the indexer misses.
Letting only these heads add a few dozen of their own tokens to the shared set recovers most of it, and does better than spending the same reads on a larger shared set.
None of this appears in perplexity, so a selector that passes the usual check can still fail to copy.

Our study uses small Qwen3 models (0.6B and 1.7B parameters) with their weights fixed, and reproduces only DeepSeek's first training stage.
In the second stage, the model adapts to its selector and the indexer is trained only on the tokens it selects~\citep{deepseekv32}, and whether this removes the failure is the main open question.
DSA is also deployed on multi-head latent attention, in which all heads read one compressed cache, whereas Qwen3 uses grouped-query attention.
Natural next steps are to apply the test to fully trained DSA models such as DeepSeek-V3.2, to extend it to larger models and other model families, and to evaluate the targeted fix on more tasks and models, including with a lighter scorer for choosing each head's added tokens.

\bibliographystyle{plainnat}
\bibliography{references}

\clearpage
\appendix

\section{Indexer training}
\label{app:indexer}
\paragraph{Indexer.}
Each indexer has $H_I{=}8$ heads with 64-dimensional queries and keys, half of whose dimensions encode token position.
It reads each layer's normalised hidden state but sends no gradients back into the model, so the model stays unchanged.

\paragraph{Training.}
The training data are documents of at least 8,192 tokens from the book, arXiv and GitHub parts of SlimPajama-6B~\citep{soboleva2023slimpajama}, cut into 9,421 windows of 8,192 tokens (77M tokens).
Each indexer is trained for 6,000 steps, one window per step, with AdamW at a learning rate of $10^{-3}$, so it sees about 49M of these tokens.
The final held-out KL is 0.13, and the three seeds agree closely in how well they match the target.

\paragraph{Continuing to 16K.}
Indexers trained on 8K windows do not work at 16K, so for the 16K results we continue each one for 1,500 steps, one 16,384-token window per step from the same sources, so it sees about 25M further tokens.
After this, their perplexity on held-out 16K text again matches that of \condC{} (4.91--4.94 against 4.96 at $k{=}256$).

\section{Head labels}
\label{app:heads}
We label heads once, in the model with full attention, on data that no evaluation uses.
For induction and previous-token heads, we use 32 sequences of 256 random tokens, each repeated twice.
A head's \emph{induction score} is how much attention it pays, from each token of the second copy, to the token that came next in the first copy.
Its \emph{previous-token score} is how much attention it pays to the token just before the current one.
Following \citet{wu2025retrieval}, a head's \emph{retrieval score} is how often its most-attended token is the needle token being copied, on 50 needle prompts of 4,096 tokens.
A head is an induction head if its induction score is at least 0.3, a previous-token head if its previous-token score is at least 0.5, and a retrieval head if its retrieval score is at least 0.1. A head can have more than one label.

\section{Task details}
\label{app:tasks}
All filler text comes from PG-19 test-set books~\citep{rae2020compressive}, and every experiment uses new prompts. All selections are compared on the same prompts.

\paragraph{Induction.}
The target is 32 different random tokens, placed at a random point between 5\% and 60\% of the way through the filler and repeated at the end of the input.
Each distractor is another 32 random tokens, sharing none with the target, placed at a random point.
The score is the fraction of the 31 predicted tokens of the repeat that the model gets right, with the correct earlier tokens given as input.

\paragraph{Needle.}
We use RULER's single-key needle format, in which one line of the form ``One of the special magic numbers for \emph{key} is: \emph{value}.'' is hidden in the text and the model is asked for the value. An answer counts as correct only if every digit is right.

\paragraph{Variable tracking.}
We use RULER's template with one worked example. A chain of five assignments is spread through the text in order, and the score is the fraction of the five variable names the model reproduces exactly.

\section{The matched budget for the targeted fix}
\label{app:budget}
The targeted fix should be compared with a larger shared set that costs the same number of reads.
When each of the 24 heads adds its own $k_s$ tokens, a token reads at most $24k_s$ extra tokens across the whole model, and fewer when some added tokens are already in the shared set.
We spread this maximum evenly over the 28 layers, giving each layer a shared budget of $k' = 256 + \lceil 24k_s/28 \rceil$, which is 270 for $k_s{=}16$ and 284 for $k_s{=}32$.
For $k_s{=}32$, this is at most 768 extra reads on top of 7,168, under 11\%.
Because the fix often reads fewer extra tokens than this maximum, the comparison favours the larger shared set.

\end{document}